\documentclass[journal]{IEEEtran}
\usepackage{amsmath,amssymb,amsfonts}
\usepackage{array}
\usepackage{booktabs}
\usepackage{tabularx}
\usepackage{cite}
\usepackage{graphicx}
\usepackage{url}
\usepackage{algorithm,algorithmic}
\usepackage{xurl}

\newtheorem{assumption}{Assumption}
\newtheorem{theorem}{Theorem}
\newtheorem{proposition}{Proposition}

\DeclareMathOperator*{\argmin}{arg\,min}

\newcommand{\R}{\mathbb{R}}
\newcommand{\A}{\mathcal{A}}

\newcommand{\D}{\mathcal{D}}
\newcommand{\E}{\mathcal{E}}
\newcommand{\F}{\mathcal{F}}
\newcommand{\G}{\mathcal{G}}

\newcommand{\Payset}{\mathcal{L}^{\rm pay}}

\newcommand{\U}{\mathcal{U}}
\newcommand{\V}{\mathcal{V}}

\newcommand{\distG}{d_{\G}}
\newcommand{\safe}{\mathcal{X}^{\rm safe}}
\newcommand{\epsx}{\varepsilon_x}
\newcommand{\figbox}[2]{%
  \IfFileExists{#1}{%
    \includegraphics[width=#2]{#1}%
  }{%
    \fbox{\begin{minipage}[c][1.45in][c]{0.82\linewidth}\centering\footnotesize
    Figure file not found
    \end{minipage}}%
  }%
}

\newenvironment{iequation}
  {\begin{math}}
  {\end{math}}

\usepackage[hidelinks,breaklinks=true]{hyperref}

\begin{document}

\title{Mixed-Dimensional Graph Coordination for Resource-Constrained Ground-Aerial Agricultural Teams}

\author{Sajad Ahmadi and Javad Mohammadpour Velni%
\thanks{Sajad Ahmadi and Javad Mohammadpour Velni are with the Dept. of Mechanical Engineering, Clemson University, Clemson, SC 29634, USA (e-mail: \{sahmadi, javadm\}@clemson.edu).}}

\markboth{}{}

\maketitle

\begin{abstract}
   This paper presents a mixed-dimensional graph-based mission coordination framework for heterogeneous ground–aerial robot teams which performing energy- and payload-constrained agricultural field operations. First, The workspace is represented as a labeled metric graph and connector route nodes in a common planning state. Then, a centralized mission coordinator screens feasible service nodes using battery reserve and payload constraints as well as assigning graph partitions to active robots. It selects prioritized service targets, extracts graph prefixes along shortest paths, and interfaces these prefixes with ground and aerial graph corridor execution models. The framework also considers service dwell times, spray payload depletion and refill, battery discharge and charging, sortie limits, along with deterministic mode transitions among service, return, and charge states. Shortest paths are then passed to an agent-wise model predictive control (MPC) interface for the ground and aerial robots. The results demonstrate that the proposed framework can effectively coordinate heterogeneous agricultural robot teams while remaining suitable for mission-level planning in real time.
\end{abstract}


\section{Introduction}
\IEEEPARstart{A}{gricultural} robotics is moving from automating individual machines toward coordinated fleets of field robots that spray, scout, and treat crops over large farms \cite{spagnuolo2025agriculturalrobotics,almtireen2026precisionrobotics,ju2022multirobot}. Unmanned aerial vehicles are now an established part of this picture, both for crop monitoring \cite{arsenoaia2026agriculturaldrones,tsouros2019uavprecag,delcerro2021uavagri} and, more recently, for chemical application with dedicated spraying drones \cite{talaeizadeh2025sprayingdrones,paul2024spray}.
On real farms, crop protection tasks can be modeled as coverage over two-dimensional field regions, while transit between regions must respect fieldwork tracks, headland passes, farm access roads, and field entrances or gates \cite{usda2020accessroad,higgins2019farmgates}. Therefore, a mission planner for such crop protection tasks has to coordinate two related decisions: how treatment effort should be allocated across crop regions, and how robots can move between crop blocks without losing track of battery energy, tank payload, timing, and return-to-base constraints.

Coverage path planning addresses the first decision by examining how a vehicle or team visits a spatial domain under obstacles, sensing, and motion constraints \cite{choset2001coverage,jayalakshmi2025cppsurvey,meng2025uavpathplanning}. In agriculture, this literature has produced route planning methods for farm machines \cite{liu2025multirobotcoverage,fu2025agriculturaluavpath}. Multi-robot coverage and coverage control methods further address workload partitioning and team coordination \cite{cortes2004coverage,bullo2009distributed}. These methods also include graph-based deployment of heterogeneous teams for precision agriculture \cite{davoodi2021graph,faryadi2021coverage}. The second decision is more closely related to vehicle routing and field logistics planning. These methods determine how machines move among spatially separated tasks while accounting for travel costs, resource limits, and operational constraints \cite{bochtis2009fieldlogistics,lopezsanchez2026fairrouting,hayakawa2026fieldtaskallocation,ahmadi2025adaptive}. However, these two bodies of work are less suited to missions that combine continuous coverage of crop blocks with travel along one-dimensional lane connectors. Also, if coverage and inter-block routing are modeled separately, then task assignment, route selection, and return feasibility can become inconsistent at the sampling instants when the coordinator makes decisions.

Heterogeneous ground-aerial teams make this coupling more needed. Agricultural ground robots are usually slow but offer longer endurance and larger tank capacity, whereas spraying drones move faster and treat a wider footprint but are limited to short sorties by their battery capacity and payload. Existing work on heterogeneous teams, like truck-drone systems, and UAV-UGV cooperation shows the value of combining these vehicle classes \cite{mathew2015planning,murray2015flying,li2016hybrid,oubbati2025uavugv}, and cooperative ground-aerial systems have been studied for precision agriculture in particular \cite{tokekar2016sensor,potena2019agricolmap,ju2018multiuav,lytridis2021cooperative,mammarella2022cooperation,ren2024integrating}. For persistent spraying, however, a good target depends on more than proximity, because payload, charging, lane access, and safe return will limit ground and aerial robots differently.

Existing task allocation, vehicle routing, UAV routing, and UAV energy models cover important parts of this setting, including capability-based assignment \cite{gerkey2004formal,korsah2013taxonomy}, depot or recharging visits \cite{sundar2014routing,schneider2014evrptw,fan2023drluavrouting}, payload-sensitive endurance in drone delivery \cite{dorling2017vehicle}, empirically grounded flight energy models \cite{zeng2017energy,abeywickrama2018comprehensive,zeng2019energy}, and energy-aware multi-UAV coverage mission planning \cite{datsko2024energy}. What remains less developed is a unified mission coordination model that, at every decision instant, updates the treatment completed in each crop block together with each robot's limitations. Such coordination is especially important when robots must alternate between treating two-dimensional crop regions and traveling along one-dimensional lane connections.

\begin{figure}[!t]
\centering
\figbox{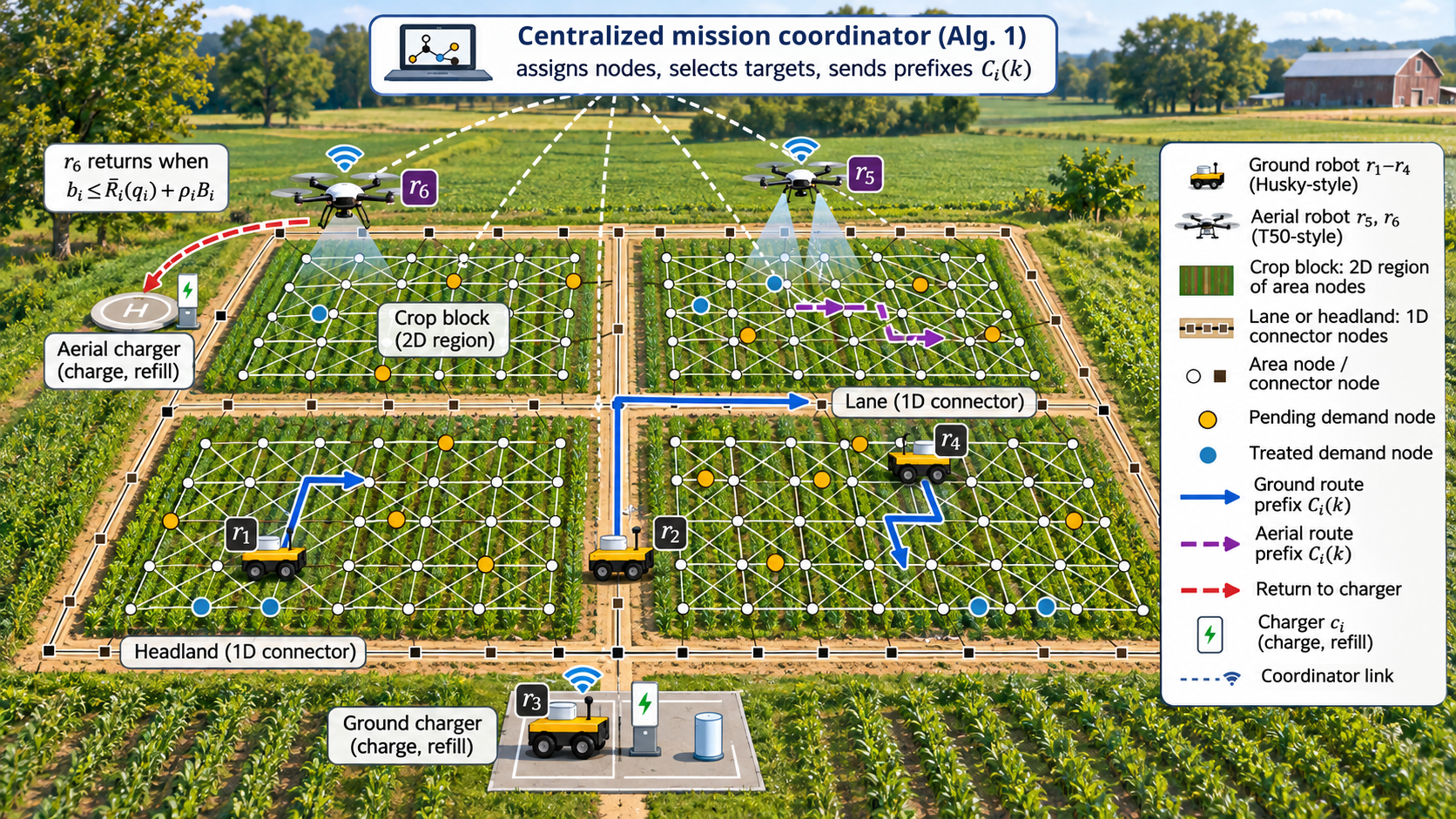}{1\columnwidth}
\caption{Illustrative mission setting. Two-dimensional crop blocks (area nodes) and one-dimensional lanes and headlands (connector nodes) are combined in one labeled graph. The centralized mission coordinator assigns pending demand nodes to the ground robots $r_1$-$r_4$ and the aerial robots $r_5$ and $r_6$, and it sends each robot a graph-route prefix $\mathcal{C}_i(k)$ that its MPC tracks. A robot returns to its charger for charging and payload refill when the return condition is met, as $r_6$ does here.}
\label{fig:concept}
\end{figure}

To represent these coupled mission variables consistently, we model the farm as a labeled metric graph (Fig.~\ref{fig:concept}). Crop blocks are represented by discretized nodes covering two-dimensional treatment regions, while lanes, headlands, and access routes are represented by nodes and edges along one-dimensional travel corridors. Both are included in a single connected graph, and each node is labeled according to whether it belongs to a crop block or a travel lane. We use the term \emph{mixed-dimensional} to describe this combination of two-dimensional treatment regions and one-dimensional transportation routes. Because treatment regions and travel routes share the same graph, the coordinator can consistently assign robots, track treatment, compute routes, and verify return feasibility. \vspace{2mm}

\noindent\textbf{Contributions:} The main contributions of this paper are as follows:
\begin{enumerate}

\item A centralized graph-based mission coordinator for heterogeneous ground–aerial teams. At each planning step, it removes infeasible treatment nodes, assigns the remaining nodes to robots, retains or selects treatment targets, computes short graph routes, and passes them to the MPC tracking layer of each vehicle.

\item A mixed-dimensional graph model that represents two-dimensional crop blocks and one-dimensional travel lanes in a single labeled graph. This model allows treatment progress, routing, payload, battery, charging, and return-to-base conditions to be updated consistently.

\item It proves that the coordinator generates valid graph routes of bounded length, maintains the modeled energy needed for a safe return, and never loses completed treatment progress.

\end{enumerate}
Simulation and scalability studies are conducted to demonstrate the benefits of the proposed framework. In the detailed case with six robots, all 360 treatment nodes are completed by 284~min on a graph with 1394 nodes, and all robots return to their chargers. All 132 scalability cases, including teams of up to 50 robots and 520 treatment nodes, also reach completion with high-level computation below 5~ms per planning step. Over 30 paired demand layouts, the proposed coordinator is faster than block-sweep and Voronoi coverage baselines on every tested mission except one, where it ties block sweep.

The remainder of the paper provides the problem formulation and the model (Section~\ref{sec:model}), the proposed energy-aware mission coordinator (Section~\ref{sec:methodology}), analysis (Section~\ref{sec:theory}), simulation studies and results (Section~\ref{sec:sim}), and concluding remarks (Section~\ref{sec:conclusion}).

\section{Problem Formulation and System Model} \label{sec:model}

In this section, we define the farm graph, service state, execution interface, and energy reserve quantities used by the coordinator. Table~\ref{tab:nomenclature} summarizes the principal notation.

\begin{table}
\caption{Principal Notation}
\label{tab:nomenclature}
\centering
\scriptsize
\begin{tabularx}{\columnwidth}{@{}p{.20\columnwidth}X p{.18\columnwidth}@{}}
\toprule
Symbol & Meaning & Units/domain \\
\midrule
$W,L$ & World and local graph frames & frames \\
$s_m$ & Local-to-world scale & m/unit \\
$\Omega=\Omega_2\cup\Omega_1$ & Farm workspace: service regions and connectors & subset of $\R^2$ \\
$\G=(\V,\E)$ & Undirected weighted graph of $\Omega$ & finite graph \\
$p_v^L,p_v^W$ & Local/world coordinates of node $v$ & units, m \\
$\ell_e,d_{\G}(u,v)$ & Edge length and graph distance & m, m \\
$\nu_v$ & Node label (region/connector) & $\{1,2\}$ \\
$\D,\D_p(k)$ & Demand and pending demand at sample $k$ & subsets of $\V$ \\
$w_v$ & Graph node weight & dimensionless \\
\mbox{$\A=\{1,\ldots,N\}$} & Robot index set & finite set \\
$\tau_i$ & Robot type (ground/aerial) & $\{g,a\}$ \\
$q_i(k),p_i(k)$ & Synchronized node and world position & node, m \\
$c_i$ & Charger node of robot $i$ & node in $\V$ \\
$m_i(k)$ & Status: serve, return, or charge & $\{0,1,2\}$ \\
$a_v(k),\V_i(k)$ & Owner of node $v$ and active partition & index, $\subset\V$ \\
$z_i(k),h_i(k)$ & Medoid and active service target & nodes in $\V$ \\
$x_v(k),\chi(k)$ & Node progress and completed demand fraction & $[0,1]$ \\
$\Delta t,T_s$ & High-level period and MPC sample time & s, s \\
$N_p,N_i(k)$ & Max and active MPC horizons & steps \\
$s_i,r_i^{\rm svc}$ & Nominal graph speed and service radius & m/s, m \\
$B_i,b_i(k)$ & Battery capacity and energy & Wh \\
$\bar\ell_i,\ell_i(k)$ & Refill and remaining spray payload & kg \\
$m_v^{\rm spray}$ & Spray mass per complete service & kg \\
$\rho_iB_i$ & Required reserve energy & Wh \\
$P_i^{\rm svc},P_i^{\rm idle}$ & Service and idle/return powers & W \\
$P_i^{\rm fly}$ & Aerial flight power model & W \\
$T_i^{\rm ch},\eta_i^{\rm ch},\gamma_i$ & Charge time, efficiency, taper coefficient & s, --, -- \\
$\F_i(k),\Payset_i(k)$ & Energy and payload feasible sets & $\subset\V,\D$ \\
$\widehat R_i(q),R_i(q)$ & Planning and certified return cost-to-go & Wh \\
$G_i^{\rm svc},G_i^{\rm ret}$ & Service and return energy per step & Wh \\
$\sigma_i(k)$ & Away-from-charger reserve margin & Wh \\
$H(k)$ & Instantaneous diagnostic cost & weighted s$^2$  \\
\bottomrule
\end{tabularx}
\end{table}

\subsection{Mixed-Dimensional Graph}
The physical farm workspace is modeled as a union of two-dimensional service regions and one-dimensional connector routes,
\begin{equation*}
\Omega= \left(\bigcup_{r=1}^{n_2}\Omega_{2,r}\right) \cup \left(\bigcup_{\ell=1}^{n_1}\Omega_{1,\ell}\right),
\label{eq:workspace}
\end{equation*}
where $\Omega_{2,r}\subset\R^2$ is a polygonal service region and $\Omega_{1,\ell}$ is a connector segment or polyline. The graph is generated in a local frame $L$ and scaled to the world frame $W$ by
\begin{iequation}
p_v^W=s_m p_v^L,
\label{eq:scale}
\end{iequation}
where $p_v^L$ and $p_v^W$ are the local and world coordinates of node $v$, and $s_m>0$ is the metric scale factor. The discretization yields an undirected graph
\begin{iequation}
\G=(\V,\E),
\label{eq:graph_size}
\end{iequation}
whose nodes are labeled by $\nu_v=1$ for every service region nodes and $\nu_v=2$ for connector nodes. For an edge $e=(u,v)\in\E$, the local and metric lengths are
\begin{equation*}
\ell_e^L=\|p_u^L-p_v^L\|_2,
\label{eq:local_edge}
\end{equation*}
\begin{equation*}
\ell_e=s_m\ell_e^L.
\end{equation*}
The graph distance used by assignment, energy screening, and graph corridor commands is
\begin{equation*}
\distG(u,v)=\min_{\Gamma:u\leadsto v}\sum_{e\in\Gamma}\ell_e,
\label{eq:graph_distance}
\end{equation*}
where $\Gamma$ is for any path from $u$ to $v$ on $\mathcal{G}$. The distance table is then computed using Dijkstra’s algorithm \cite{dijkstra1959note} to determine the shortest paths between all pairs of nodes.

The demand set $\D\subset\V$ contains the nodes that require dwell time for the service. Static graph weights are assigned by
\begin{equation*}
w_v= \begin{cases}
  w_{\rm dem}, & v\in\D,\\
  w_{\rm area}, & v\notin\D \text{ and } \nu_v=1,\\
  w_{\rm conn}, & \nu_v=2,
\end{cases}
\label{eq:weights}
\end{equation*}
where $w_{\rm dem}>0$ and $w_{\rm area},w_{\rm conn}\ge0$ are design parameters. Only nodes in $\D$ contribute to completion, and only pending nodes receive service credit.

\subsection{Mission State and Service Progress}
Robot $i\in\A=\{1,\ldots,N\}$ has type $\tau_i\in\{g,a\}$,
synchronized node $q_i(k)\in\V$, world position $p_i(k)$,
battery energy $b_i(k)$, remaining spray payload $\ell_i(k)$,
and status $m_i(k)\in\{0,1,2\}$, where
$0=\mathrm{serve}$, $1=\mathrm{return}$, and $2=\mathrm{charge}$.

Mode changes are triggered by sortie time limits, payload availability, low battery state of charge, and recharge completion, as well as mission completion. Service progress $x_v(k)\in[0,1]$ is stored for every graph node, while completion is evaluated only over $\D$ as
\begin{subequations}\label{eq:service_progress}
\begin{equation}
\chi(k) = \frac{1}{|\D|} \sum_{v\in\D} \mathbf{1}\{x_v(k)\ge 1-\epsx\},
\label{eq:completion_fraction}
\end{equation}
\begin{equation}
\D_p(k) = \{v\in\D:x_v(k)<1-\epsx\},
\label{eq:pending_set}
\end{equation}
\end{subequations}
where $\chi(k)$ is the fraction of demand nodes whose service is complete, and $\D_p(k)\subseteq\D$ is the set of pending demand nodes that have not yet reached the completion threshold. The parameter $\epsx\in(0,1)$ is a numerical completion tolerance.

Service reachability uses a metric that depends on the robot type as
\begin{equation}
d_i^{\rm svc}(k,v)= \begin{cases}
  \distG(q_i(k),v), & \tau_i=g,\\
  \|\pi_{xy}(p_i(k))-p_v^W\|_2, & \tau_i=a,
\end{cases}
\label{eq:service_metric}
\end{equation}
where $\pi_{xy}$ maps the aerial vehicle position onto the ground plane. Therefore, service depends only on the horizontal distance to a node. A pending node is reachable for service when
\begin{equation*}
d_i^{\rm svc}(k,v)\le r_i^{\rm svc}.
\label{eq:service_reachability}
\end{equation*}
In this experiment, aerial vehicles are also assigned and routed on graph corridors. The Euclidean aerial footprint in \eqref{eq:service_metric} is used only to decide whether a demand node can be serviced from the reached graph corridor position.

At the service update instant after the motion, define
\begin{equation}
\mathcal{R}_i(k)=\{v\in\D_p(k):m_i(k)=0,\;d_i^{\rm svc}(k,v)\le r_i^{\rm svc}\}.
\label{eq:reachable_service_set}
\end{equation}
If the retained target $h_i(k)$ lies in $\mathcal{R}_i(k)$, robot $i$ continues servicing that target. Otherwise, it selects
\begin{equation}
v_i^{\rm svc}(k)=\argmin_{v\in\mathcal{R}_i(k)} d_i^{\rm svc}(k,v),
\label{eq:selected_service_node}
\end{equation}
with ties broken deterministically in lexicographic order. Also, if $\mathcal{R}_i(k)=\emptyset$, then $v_i^{\rm svc}(k)=\emptyset$. For each demand node,
\begin{equation}
\mathcal{I}_v(k)=\{i\in\A: v_i^{\rm svc}(k)=v\},
\label{eq:service_event_set}
\end{equation}
if $\mathcal{I}_v(k)$ is nonempty, one service event is credited to a single robot $i_v^\star(k)$ using the same target retention rule, with remaining ties broken by robot index.

The credited service time during sample $k$ is
\begin{iequation}
\tau_i^{\rm svc}(k)=
\max\left\{0,\Delta t-\min\left(\Delta t,t_i^{\rm arr}(k)\right)\right\},
\label{eq:service_credit}
\end{iequation}
where $t_i^{\rm arr}(k)$ is the first substep arrival time to the synchronized endpoint within the node tolerance radius. For a credited demand node, the planned progress increment is
\begin{equation}
\Delta x_{i_v^\star}^{\rm plan}(k)= \min\left\{1-x_v(k),\frac{\tau_{i_v^\star}^{\rm svc}(k)}{\max(\delta_{i_v^\star},\Delta t)}\right\},
\label{eq:planned_service_update}
\end{equation}
where $\delta_i$ is the service dwell time for robot $i$. The spray mass required for one complete service of demand node $v$ is
\begin{equation*}
m_v^{\rm spray}=\rho_\ell a_{\rm app}\frac{A_v}{10^4},
\label{eq:spray_mass}
\end{equation*}
where $\rho_\ell$ is liquid density, $a_{\rm app}$ is the application rate in L/ha, and $A_v$ is the patch area in m$^2$. The factor $10^4$ converts hectares to square meters. The progress increment limited by available payload is
\begin{equation}
\Delta x_{i_v^\star}(k)= \min\left\{ \Delta x_{i_v^\star}^{\rm plan}(k), \frac{\ell_{i_v^\star}(k)}{m_v^{\rm spray}} \right\},
\label{eq:payload_limited_service_update}
\end{equation}
and the state update is
\begin{equation}
\begin{aligned}
  x_v(k+1)&=\min\{1,x_v(k)+\Delta x_{i_v^\star}(k)\},\\
  \ell_{i_v^\star}(k+1)&=\max\{0,\ell_{i_v^\star}(k)-m_v^{\rm spray}\Delta x_{i_v^\star}(k)\}.
\end{aligned}
\label{eq:service_update}
\end{equation}
Payload is refilled to $\bar\ell_i$ when robot $i$ charges at its charger.

\subsection{MPC Execution Interface}
At every high-level sample, each moving robot receives a graph corridor path prefix in world coordinates
\begin{equation}
\mathcal{C}_i(k)=(c_{i,0},c_{i,1},\ldots,c_{i,M_i}),\qquad c_{i,0}=p_i(k),
\label{eq:polyline}
\end{equation}
with polyline arclength $|\mathcal{C}_i|$. The MPC sample time is $T_s$, and the prediction horizon is
\begin{equation}
N_i(k)=\min\left\{N_p,\left\lceil\frac{\Delta t}{T_s}\right\rceil\right\},
\label{eq:substeps}
\end{equation}
where $N_p$ is the maximum prediction horizon. The position reference is sampled along the graph corridor at nominal graph speed $s_i$, defined as
\begin{equation}
p_{i,j}^{\rm ref}=\mathcal{C}_i\!\left(\min\{j s_iT_s,|\mathcal{C}_i|\}\right),\quad j=1,\ldots,N_i,
\label{eq:path_reference}
\end{equation}
where $\mathcal{C}_i(\sigma)$ denotes the point at arclength $\sigma$ from $c_{i,0}$. For ground robots, $p_{i,j}^{\rm ref}$ is this planar graph corridor point. For aerial robots, $p_{i,j}^{\rm ref}$ denotes the three-dimensional reference obtained by augmenting the planar graph corridor sample with the altitude reference generated by \eqref{eq:smooth_altitude}, so $p_{i,j}^{\rm ref}=[(p_{xy,i,j}^{\rm ref})^T\;p_{z,i,j}^{\rm ref}]^T\in\mathbb{R}^3$.

The MPC decision variables for robot $i$ are the predicted control sequence $\mathbf{u}_i=(u_{i,0},\ldots,u_{i,N_i-1})$ and the associated state sequence $\mathbf{x}_i=(x_{i,0},\ldots,x_{i,N_i})$. In compact form, the agent-wise MPC problem is
\begin{subequations}\label{eq:generic_mpc}
\begin{equation}
\min_{\mathbf{x}_i,\mathbf{u}_i}\quad J_i(\mathbf{x}_i,\mathbf{u}_i;p_i^{\rm ref})
\label{eq:generic_mpc_objective}
\end{equation}
\begin{equation}
\mathrm{s.t.}\qquad x_{i,0}=\hat{x}_i(k)
\label{eq:generic_mpc_initial}
\end{equation}
\begin{equation}
x_{i,j+1} = f_{\tau_i}(x_{i,j},u_{i,j},T_s), \qquad j=0,\ldots,N_i-1
\label{eq:generic_mpc_dynamics}
\end{equation}
\begin{equation}
g_{\tau_i}(x_{i,j},u_{i,j},u_{i,j-1}) \le 0, \qquad j=0,\ldots,N_i-1
\label{eq:generic_mpc_constraints}
\end{equation}
\begin{equation}
u_{i,-1}=u_i(k^-),
\label{eq:previous_input}
\end{equation}
\end{subequations}
where $u_i(k^-)$ is the last control applied before the current high-level solve. At the initialization, $u_{i,-1}$ is set to zero. For ground vehicles, this gives $u_{i,-1}^g=[v_{i,-1}\;\omega_{i,-1}]^T$, and for aerial vehicles it gives the previous acceleration $a_{i,-1}$.

The MPC layer runs separately for each agent. It tracks the graph corridor reference and does not optimize service assignment, target selection, charging, or multi-robot collision avoidance. The following two models specify $f_{\tau_i}$, $g_{\tau_i}$, and $J_i$ for the two vehicle classes.

For the ground robots, $\tau_i=g$. Therefore, the functions in
\eqref{eq:generic_mpc} are
$f_{\tau_i}=f_g$, $g_{\tau_i}=g_g$, and $J_i=J_i^g$.
The ground robot state and input are
\begin{equation}
x^g_{i,j} = \begin{bmatrix} p_{x,i,j} & p_{y,i,j} & \theta_{i,j} \end{bmatrix}^{T}, \qquad u^g_{i,j} = \begin{bmatrix} v_{i,j} & \omega_{i,j} \end{bmatrix}^{T}.
\label{eq:husky_state_input}
\end{equation}

The ground robot transition map $f_g$ is given by midpoint unicycle discretization
\begin{equation}
\begin{aligned}
  x^g_{i,j+1} &= f_g \left( x^g_{i,j}, u^g_{i,j}, T_s \right) \\
  &\triangleq \begin{bmatrix}
    p_{x,i,j} + T_s v_{i,j} \cos\left( \theta_{i,j} + \frac{1}{2}\omega_{i,j}T_s \right) \\[1mm]
    p_{y,i,j} + T_s v_{i,j} \sin\left( \theta_{i,j} + \frac{1}{2}\omega_{i,j}T_s \right) \\[1mm]
    \operatorname{wrap}_{[-\pi,\pi]} \left( \theta_{i,j} + \omega_{i,j}T_s \right)
  \end{bmatrix}.
\end{aligned}
\label{eq:husky_dynamics}
\end{equation}

The ground robot constraint map $g_g$ collects the bounds on
speed, yaw rate, and input rate as
\begin{equation}
\begin{aligned}
  g_g\left( x^g_{i,j}, u^g_{i,j}, u^g_{i,j-1} \right) \triangleq \begin{bmatrix}
    -v_{i,j} \\
    v_{i,j}-v_g^{\max} \\
    \omega_{i,j}-\omega_g^{\max} \\
    -\omega_{i,j}-\omega_g^{\max} \\
    v_{i,j}-v_{i,j-1}-a_g^{\max}T_s \\
    -v_{i,j}+v_{i,j-1}-a_g^{\max}T_s \\
    \omega_{i,j}-\omega_{i,j-1}-\alpha_g^{\max}T_s \\
    -\omega_{i,j}+\omega_{i,j-1}-\alpha_g^{\max}T_s
  \end{bmatrix} \le \mathbf{0}.
\end{aligned}
\label{eq:husky_constraints}
\end{equation}
The state argument is retained to match the common
constraint map interface in \eqref{eq:generic_mpc}, although
the ground constraints depend only on the current and previous
inputs.

The ground MPC objective $J_i=J_i^g$ is
\begin{subequations}\label{eq:husky_cost}
\begin{equation}
J_i^g = J_{p,i}^g + J_{u,i}^g + J_{\Delta u,i}^g,
\label{eq:husky_cost_total}
\end{equation}

\begin{equation}
J_{p,i}^g = q_{p,g} \sum_{j=1}^{N_i} \left\| p_{i,j}-p_{i,j}^{\rm ref} \right\|_2^2 + q_{f,g} \left\| p_{i,N_i}-p_{i,N_i}^{\rm ref} \right\|_2^2,
\label{eq:husky_cost_tracking}
\end{equation}

\begin{equation}
J_{u,i}^g = r_{u,g} \sum_{j=0}^{N_i-1} \left\| \begin{bmatrix} v_{i,j} \\ L_i\omega_{i,j} \end{bmatrix} \right\|_2^2,
\label{eq:husky_cost_control}
\end{equation}

\begin{equation}
J_{\Delta u,i}^g = r_{\Delta u,g} \sum_{j=0}^{N_i-1} \left\| \begin{bmatrix}
  v_{i,j}-v_{i,j-1} \\
  L_i\left( \omega_{i,j}-\omega_{i,j-1} \right)
\end{bmatrix} \right\|_2^2.
\label{eq:husky_cost_rate}
\end{equation}
\end{subequations}
Here, $q_{p,g}$, $q_{f,g}$, $r_{u,g}$, and
$r_{\Delta u,g}$ are nonnegative weights, and $L_i$ is the scaling parameter.

For an aerial robot, $\tau_i=a$. Therefore, the functions in
\eqref{eq:generic_mpc} are
$f_{\tau_i}=f_a$, $g_{\tau_i}=g_a$, and $J_i=J_i^a$.
The aerial robot state and input are
\begin{equation}
\begin{aligned}
  x^a_{i,j} &= \begin{bmatrix} p_{x,i,j} & p_{y,i,j} & p_{z,i,j} & v_{x,i,j} & v_{y,i,j} & v_{z,i,j} \end{bmatrix}^{T}, \\
  u^a_{i,j} &= \begin{bmatrix} a_{x,i,j} & a_{y,i,j} & a_{z,i,j} \end{bmatrix}^{T}.
\end{aligned}
\label{eq:aerial_state_input}
\end{equation}
Define
\begin{equation}
\begin{aligned}
  p_{i,j} &= \begin{bmatrix} p_{x,i,j} & p_{y,i,j} & p_{z,i,j} \end{bmatrix}^{T}, \\
  v_{i,j} &= \begin{bmatrix} v_{x,i,j} & v_{y,i,j} & v_{z,i,j} \end{bmatrix}^{T}, \\
  a_{i,j} &= \begin{bmatrix} a_{x,i,j} & a_{y,i,j} & a_{z,i,j} \end{bmatrix}^{T}.
\end{aligned}
\label{eq:aerial_vector_definitions}
\end{equation}

The aerial robot transition map $f_a$ is the discrete
double integrator,
\begin{equation}
\begin{aligned}
  x^a_{i,j+1} &= f_{\tau_i} \left( x^a_{i,j}, u^a_{i,j}, T_s \right) \\
  &= f_a \left( x^a_{i,j}, u^a_{i,j}, T_s \right) \\
  &\triangleq \begin{bmatrix}
    p_{i,j} + T_s v_{i,j} + \frac{1}{2}T_s^2 a_{i,j} \\[1mm]
    v_{i,j} + T_s a_{i,j}
  \end{bmatrix}.
\end{aligned}
\label{eq:aerial_dynamics}
\end{equation}

The altitude reference is generated using the smooth
transition polynomial
\begin{equation}
\beta(\lambda) = \lambda^2(3-2\lambda), \qquad \lambda\in[0,1],
\label{eq:smooth_altitude}
\end{equation}
which transitions from ground altitude to cruise altitude over
the specified takeoff transition time, and from cruise altitude
to ground altitude during landing.

Define the horizontal velocity and acceleration vectors as
\begin{equation}
v_{xy,i,j} = \begin{bmatrix} v_{x,i,j} & v_{y,i,j} \end{bmatrix}^{T}, \qquad a_{xy,i,j} = \begin{bmatrix} a_{x,i,j} & a_{y,i,j} \end{bmatrix}^{T}.
\label{eq:aerial_horizontal_vectors}
\end{equation}

The aerial robot constraint map $g_a$ collects the horizontal
and vertical velocity and acceleration bounds as
\begin{equation}
\begin{aligned}
  g_a \left( x^a_{i,j}, u^a_{i,j}, u^a_{i,j-1} \right) &\triangleq \begin{bmatrix}
    \|v_{xy,i,j}\|_2-v_{xy,a}^{\max} \\
    v_{z,i,j}-v_{z,a}^{\max} \\
    -v_{z,i,j}-v_{z,a}^{\max} \\
    \|a_{xy,i,j}\|_2-a_{xy,a}^{\max} \\
    a_{z,i,j}-a_{z,a}^{\max} \\
    -a_{z,i,j}-a_{z,a}^{\max}
  \end{bmatrix} \le \mathbf{0}.
\end{aligned}
\label{eq:aerial_constraints}
\end{equation}

The aerial MPC objective $J_i=J_i^a$ is
\begin{subequations}\label{eq:aerial_cost}
\begin{equation}
J_i^a = J_{p,i}^a + J_{u,i}^a + J_{\Delta u,i}^a + J_{v,i}^a,
\label{eq:aerial_cost_total}
\end{equation}

\begin{equation}
J_{p,i}^a = q_{p,a} \sum_{j=1}^{N_i} \left\| p_{i,j}-p_{i,j}^{\rm ref} \right\|_2^2 + q_{f,a} \left\| p_{i,N_i}-p_{i,N_i}^{\rm ref} \right\|_2^2,
\label{eq:aerial_cost_tracking}
\end{equation}

\begin{equation}
J_{u,i}^a = r_{u,a} \sum_{j=0}^{N_i-1} \|a_{i,j}\|_2^2,
\label{eq:aerial_cost_control}
\end{equation}

\begin{equation}
J_{\Delta u,i}^a = r_{\Delta u,a} \sum_{j=0}^{N_i-1} \|\Delta a_{i,j}\|_2^2,
\label{eq:aerial_cost_rate}
\end{equation}

\begin{equation}
J_{v,i}^a = q_{v,a} \sum_{j=1}^{N_i} \|v_{xy,i,j}\|_2^2,
\label{eq:aerial_cost_speed}
\end{equation}
\end{subequations}
where
$\Delta a_{i,j}=a_{i,j}-a_{i,j-1}$ for
$j=0,\ldots,N_i-1$, with $a_{i,-1}$ defined by
\eqref{eq:previous_input}. The horizontal speed penalty is a
regularizer in the planning level and not an aerodynamic drag model.

The receding horizon interpretation is as follows. At sample $k$, the high-level mission coordinator generates $\mathcal{C}_i(k)$, the MPC problem \eqref{eq:generic_mpc} is attempted over $N_i$ substeps, and the resulting interval trajectory is used to update the synchronized graph node and service state.

\subsection{Battery and Return Reserve Models}
We model the battery accurately enough for route, mission, and charging planning, but not for detailed battery or vehicle physics analysis. For a ground vehicle, the interval energy is
\begin{equation}
E_i^g(k)=\mu_i d_i(k)+P_i^{\rm idle}\frac{\Delta t-\tau_i^{\rm svc}(k)}{3600}+P_i^{\rm svc}\frac{\tau_i^{\rm svc}(k)}{3600},
\label{eq:ground_energy}
\end{equation}
where $d_i(k)$ is the executed metric distance in sample $k$ and $\mu_i$ is the ground motion energy coefficient. Aerial vehicles use
\begin{equation}
P_i^{\rm fly}(v_{xy},v_z)=P_i^{\rm hover}+\kappa_{d,i}\|v_{xy}\|_2^2+\kappa_{c,i}\max(v_z,0),
\label{eq:flight_power}
\end{equation}
with a hover power that depends on the current payload,
\begin{equation}
P_i^{\rm hover}=P_i^{\rm hover,ref}\left(\frac{m_i^{\rm body}+m_i^{\rm payload}}{m_i^{\rm ref}}\right)^{3/2}.
\label{eq:hover_power}
\end{equation}
Here $m_i^{\rm payload}$ is the aerial payload mass at the beginning of the high-level interval. With reconstructed MPC substep velocities, the aerial interval energy is
\begin{equation}
E_i^a(k)=\sum_{j=1}^{N_i}P_i^{\rm fly}(v_{xy,i,j},v_{z,i,j})\frac{\Delta t}{3600N_i}+P_i^{\rm svc}\frac{\tau_i^{\rm svc}(k)}{3600}.
\label{eq:aerial_energy}
\end{equation}
For service and return modes,
\begin{equation}
b_i(k+1)=\max\{0,b_i(k)-E_i(k)\},
\label{eq:battery_discharge}
\end{equation}
where $E_i(k)=E_i^g(k)$ for $\tau_i=g$ and $E_i(k)=E_i^a(k)$ for $\tau_i=a$. In charge mode,
\begin{equation}
\begin{aligned}
  b_i(k+1)=\min\{B_i,\;&b_i(k)+\frac{B_i}{T_i^{\rm ch}}\eta_i^{\rm ch}\\
  &\times \max\left(\eta_i^{\rm min},1-\gamma_i\frac{b_i(k)}{B_i}\right)\Delta t\}.
\end{aligned}
\label{eq:charge_update}
\end{equation}
where $T_i^{\rm ch}$ is the nominal full charge time, $\eta_i^{\rm ch}$ is charge efficiency, $\gamma_i$ controls charge taper, and $\eta_i^{\rm min}>0$ enforces a minimum taper factor.

Return screening uses planning energy estimates. Let
\begin{equation*}
t_i^{\rm trav}(q,v)=\frac{d_i(q,v)}{s_i},
\label{eq:travel_samples}
\end{equation*}
where $d_i$ is the planning distance used by robot $i$.
For ground vehicles, the outbound and return planning energies are
\begin{subequations}\label{eq:ground_planning_energy}
\begin{equation}
E_i^{\rm out}(q,v) = \mu_i d_i(q,v) + P_i^{\rm idle} \frac{t_i^{\rm trav}(q,v)}{3600}.
\label{eq:ground_outbound_energy}
\end{equation}
\begin{equation}
E_i^{\rm ret}(q,c_i) = \mu_i d_i(q,c_i) + P_i^{\rm idle} \frac{t_i^{\rm trav}(q,c_i)}{3600}.
\label{eq:ground_return_energy}
\end{equation}
\end{subequations}

For aerial vehicles, the screening model uses the nominal flight power at the graph speed. In this planning formula, $P_i^{\rm fly}(s_i,0)$ denotes $P_i^{\rm fly}(v_{xy},0)$ for any horizontal velocity vector satisfying $\|v_{xy}\|_2=s_i$. Also, the direction does not affect the results because \eqref{eq:flight_power} depends on $v_{xy}$ only through its norm:
\begin{subequations}\label{eq:aerial_planning_energy}
\begin{equation}
E_i^{\rm out}(q,v) = P_i^{\rm fly}(s_i,0) \frac{t_i^{\rm trav}(q,v)}{3600}.
\label{eq:aerial_outbound_energy}
\end{equation}
\begin{equation}
E_i^{\rm ret}(q,c_i) = P_i^{\rm fly}(s_i,0) \frac{t_i^{\rm trav}(q,c_i)}{3600}.
\label{eq:aerial_return_energy}
\end{equation}
\end{subequations}

For a formal return reserve certificate, the return function must upper bound the return cost of each step as realized by the simulator. Let $\U_i^{\rm ret}(q)$ be the graph nodes reachable by one admissible return prefix toward $c_i$ within $s_i\Delta t$, excluding successors that make no progress when $q\ne c_i$ and let $G_i^{\rm ret}(q,u)$ be the discharge for that prefix. A sufficient certified return function is then given by the Bellman recursion:
\begin{equation}
R_i(q)= \begin{cases}
  0, & q=c_i,\\[1mm]
  \displaystyle \min_{u\in\U_i^{\rm ret}(q)} \left( G_i^{\rm ret}(q,u)+R_i(u) \right), & \substack{q\ne c_i,\\ \U_i^{\rm ret}(q)\ne\emptyset},\\[3mm]
  \infty, & \substack{q\ne c_i,\\ \U_i^{\rm ret}(q)=\emptyset}.
\end{cases}
\label{eq:return_energy_function}
\end{equation}

\section{Proposed Energy-Aware Mission Coordinator}
\label{sec:methodology}
The coordinator runs once per high-level sample. It is centralized and deterministic. It evaluates return reserve and payload conditions, assigns graph nodes to feasible active robots, computes medoid and prioritized service targets, extracts path prefixes that are admissible on the graph, invokes the agent-wise MPC execution interface and updates service, payload, battery, and mode states.

Let
\begin{iequation}
\A_0(k)=\{i\in\A:m_i(k)=0\}
\label{eq:active_set}
\end{iequation}
be the set of robots in service mode. For active robot $i$ and graph node $v$, define the travel time score, that depend on the robot type, as
\begin{equation}
T_{iv}(k)=\frac{d_i(q_i(k),v)}{s_i\eta_i(v)},
\label{eq:type_time}
\end{equation}
where $d_i$ is the planning distance metric, $s_i$ is the nominal graph speed, and $\eta_i(v)$ is an efficiency factor that depends on the node label
\begin{equation}
\eta_i(v)= \begin{cases}
  \eta_{\tau_i}^{\rm area}, & \nu_v=1,\\
  \eta_{\tau_i}^{\rm conn}, & \nu_v=2.
\end{cases}
\label{eq:efficiency}
\end{equation}
A graph node is energy feasible for active service robot $i$ if moving from the current node to that node, retaining one service allowance, and returning to the charger leaves the required reserve:
\begin{equation}
\begin{aligned}
  \F_i(k)=\{v\in\V: &E_i^{\rm out}(q_i(k),v)+E_i^{\rm ret}(v,c_i)\\
  &+E_i^{\rm svc}(\Delta t)+\rho_iB_i\le b_i(k)\}.
\end{aligned}
\label{eq:feasible_set}
\end{equation}
Here, the service allowance $E_i^{\rm svc}(\Delta t)$ is the energy of one sample of service without motion, that is, $P_i^{\rm svc}\Delta t/3600$ for a ground robot by \eqref{eq:ground_energy} and $(P_i^{\rm fly}(0,0)+P_i^{\rm svc})\Delta t/3600$ for an aerial robot by \eqref{eq:aerial_energy}.
Payload feasibility for demand nodes is
\begin{equation}
\begin{aligned}
  \Payset_i(k)=\{v\in\D: &\ell_i(k)+\varepsilon_\ell \\
  &\ge \min((1-x_v(k))m_v^{\rm spray},m_v^{\rm spray})\}.
\end{aligned}
\label{eq:payload_feasible_set}
\end{equation}
An empty payload prevents new service assignments but does not prevent connector motion or return-to-charger motion.

The screened assignment score is
\begin{equation}
\widetilde{T}_{iv}(k)= \begin{cases}
  T_{iv}(k), & \begin{aligned}[t]
    &m_i(k)=0,\; v\in\F_i(k),\\
    &v\notin\D\ \text{or}\ v\in\Payset_i(k),
  \end{aligned}\\
  \infty, & \mathrm{otherwise},
\end{cases}
\label{eq:screened_score}
\end{equation}
and the owner of node $v$ is
\begin{equation}
a_v(k)= \begin{cases}
  \argmin_{i\in\A}\widetilde{T}_{iv}(k), & \min_{i\in\A}\widetilde{T}_{iv}(k)<\infty,\\
  0, & \min_{i\in\A}\widetilde{T}_{iv}(k)=\infty.
\end{cases}
\label{eq:assignment}
\end{equation}
The active partition of robot $i$ is $\V_i(k)=\{v\in\V:a_v(k)=i\}$. Nodes with $a_v(k)=0$ are unassigned at the current sample. For each nonempty active partition, the graph medoid target is
\begin{equation}
z_i(k)=\argmin_{z\in \V_i(k)} \sum_{v\in \V_i(k)} w_v \left(\frac{d_i(z,v)}{s_i\eta_i(v)}\right)^2.
\label{eq:medoid_current}
\end{equation}
A prioritization layer then retains an unfinished target when possible. Robots are processed in increasing index order, and a pending demand node is claimed at sample $k$ once an earlier robot in this order retains it or selects it as its service target; otherwise, it is unclaimed. A robot that retains no target selects
\begin{equation}
h_i(k)=\argmin_{v\in \D_i^{\rm cand}(k)}\frac{d_i(q_i(k),v)}{w_v}
\label{eq:service_target}
\end{equation}
from a candidate set $\D_i^{\rm cand}(k)$. Let $\D_i^{\rm own}(k)=\{v\in\V_i(k)\cap\D_p(k):v\text{ is unclaimed}\}$ denote the unclaimed pending nodes assigned to robot $i$. If $\D_i^{\rm own}(k)\ne\emptyset$, then $\D_i^{\rm cand}(k)=\D_i^{\rm own}(k)$. Because \eqref{eq:assignment} gives each node to the robot that can reach it first, a fast robot can own more nodes than it can serve soon, while a slower robot runs out of assigned work. If $\D_i^{\rm own}(k)=\emptyset$, the candidate set therefore contains every unclaimed pending node that passes the feasibility tests,
\begin{equation}
\D_i^{\rm cand}(k)=\{v\in\D_p(k)\cap\F_i(k)\cap\Payset_i(k): v\text{ is unclaimed}\}.
\label{eq:fallback_candidates}
\end{equation}
This work-conserving fallback changes the target selection but not the assignment \eqref{eq:assignment}, and its candidates remain subject to the energy test \eqref{eq:feasible_set}.
The graph target $g_i(k)$ of a robot in service mode is its retained target, if any, and otherwise $h_i(k)$; if neither exists, $g_i(k)=z_i(k)$. A robot in return mode uses $g_i(k)=c_i$.

\begin{figure}[!t]
\centering
\includegraphics[width=\columnwidth]{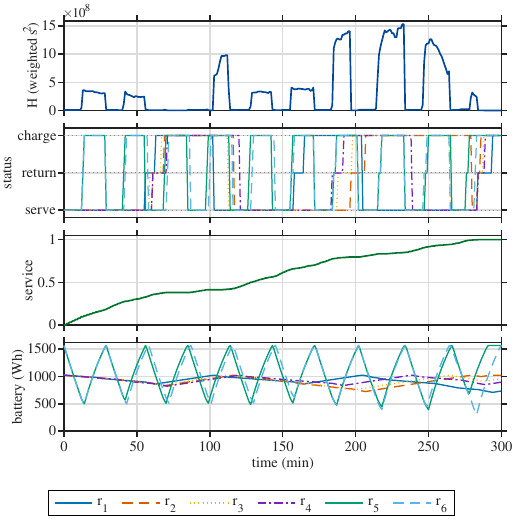}
\caption{Histories of diagnostic cost, robot modes, service completion, and battery state in the detailed run. The diagnostic cost $H$ is instantaneous, so low values do not imply completion; it can drop when partitions become empty or robots charge. Aerial robots show repeated discharge/charge cycles, meanwhile ground robots discharge more slowly. Minimum raw battery fractions are 0.693 for the ground fleet and 0.194 for the aerial fleet. The time axes of Figs.~\ref{fig:history}--\ref{fig:aerial_execution} end at 300 min, since all robots are parked at their chargers from 294 min; the remaining ground recharging ends at 371 min.}
\label{fig:history}
\end{figure}

The diagnostic cost plotted in the simulations is
\begin{subequations}\label{eq:diagnostic_cost}
\begin{equation}
\begin{aligned} H_{\rm svc}(k) ={}& \sum_{i\in\A_0(k)} \sum_{v\in\V_i(k)} w_v \left( \frac{d_i(q_i(k),v)}{s_i\eta_i(v)} \right)^2, \end{aligned}
\label{eq:diagnostic_service_cost}
\end{equation}
\begin{equation}
H_{\rm ret}(k) = \sum_{i:m_i(k)=1} \left( \frac{d_i(q_i(k),c_i)}{s_i} \right)^2,
\label{eq:diagnostic_return_cost}
\end{equation}
\begin{equation}
H(k) = H_{\rm svc}(k) + H_{\rm ret}(k).
\label{eq:diagnostic_total_cost}
\end{equation}
\end{subequations}
Charging robots contribute no diagnostic cost. Since
$H(k)$ in \eqref{eq:diagnostic_total_cost} only reflects
the current service assignment and return costs defined
in \eqref{eq:diagnostic_service_cost} and
\eqref{eq:diagnostic_return_cost}, respectively, it can
decrease when feasible partitions become empty or robots
enter charging mode, even if unfinished demand remains.
Moreover, $H(k)$ is not guaranteed to decrease
monotonically and may approach zero before mission
completion, as illustrated in Fig.~\ref{fig:history}.
Therefore, it is used only as an instantaneous diagnostic
rather than a Lyapunov function or a convergence measure.
Mission completion is evaluated separately using the
completed demand fraction $\chi(k)$ defined in
\eqref{eq:completion_fraction}.

\begin{algorithm}[!ht]
\caption{Centralized high-level receding-horizon mission coordinator.}
\label{alg:high-level-supervisor}
\begin{algorithmic}[1]
\renewcommand{\algorithmicrequire}{\textbf{Input:}}
\renewcommand{\algorithmicensure}{\textbf{Output:}}

\REQUIRE Graph $\G$, distance table, demand set $\D$, chargers
$\{c_i\}$, robot parameters, and horizon $K$.

\ENSURE Robot, service, battery, payload, mode, and diagnostic
histories.

\STATE Initialize $q_i(0)=c_i$, $p_i(0)=p_{c_i}^W$,
$b_i(0)=B_i$, $\ell_i(0)=\bar\ell_i$, $m_i(0)=0$,
$h_i(0)=0$, and $x_v(0)=0$.

\FOR{$k=0,\ldots,K-1$}

    \STATE Apply the return condition \eqref{eq:return_trigger},
    the sortie time limit, and the payload-feasibility test
    \eqref{eq:payload_feasible_set}; set triggered robots to
    return mode.

    \STATE Compute $\widetilde{T}_{iv}(k)$ and $a_v(k)$ using
    \eqref{eq:screened_score}-\eqref{eq:assignment}.\label{alg:line_assign}

    \STATE Set
    $\V_i(k)=\{v\in\V:a_v(k)=i\}$; compute $z_i(k)$ and
    $h_i(k)$ using
    \eqref{eq:medoid_current}-\eqref{eq:fallback_candidates}, and
    compute $H(k)$ using \eqref{eq:diagnostic_cost}.

    \STATE Leave nodes with $a_v(k)=0$ in
    \eqref{eq:assignment} unassigned until a later sample.\label{alg:line_unassigned}

    \STATE For each serve or return robot, choose target
    $g_i(k)$ and extract a graph prefix of whole edges along a
    shortest path according to \eqref{eq:shortest_neighbor};
    hold if no admissible progress edge fits.

    \STATE
    Solve the

    agent-wise
    MPC problem \eqref{eq:generic_mpc}
    using the dynamics, constraints, and
    objective function corresponding to robot type $\tau_i$.

    \STATE Enforce the graph corridor; resolve service ties and
    update service and payload using
    \eqref{eq:service_event_set}-\eqref{eq:service_update}.

    \STATE Update the battery
    \eqref{eq:battery_discharge}, and synchronize the robot
    position and graph node states.

    \STATE Apply status changes after motion; update charging
    according to \eqref{eq:charge_update}. Charging robots
    refill payload and re-enter service only after full charge.

    \STATE Store the state snapshot at
    $t=(k+1)\Delta t$.

\ENDFOR
\end{algorithmic}
\end{algorithm}

Robots in service mode are commanded to return when
\begin{equation}
b_i(k)\le \widehat R_i(q_i(k))+\rho_iB_i,
\label{eq:return_trigger}
\end{equation}
when their sortie timer expires, or when they lack sufficient payload for a new service node while away from the charger. Here, $\widehat R_i(q)=E_i^{\rm ret}(q,c_i)$ is the planning return energy of \eqref{eq:ground_return_energy} or \eqref{eq:aerial_return_energy}, whereas the certified return function $R_i$ in \eqref{eq:return_energy_function} is used in the analysis of Section~\ref{sec:theory}.

\subsection{Path Prefix Extraction and Architecture}
The high-level target is then converted into a graph prefix made of whole edges, using the table of shortest paths. From node $q$ towards target $g=g_i(k)$, a neighbor $u$ is accepted when it lies on a stored shortest path,
\begin{equation}
\ell^L(q,u)+d_{\G}^L(u,g)=d_{\G}^L(q,g),
\label{eq:shortest_neighbor}
\end{equation}
within tolerance $\varepsilon_{\rm sp}$ and when the edge fits within the remaining local budget $L^L=s_i\Delta t/s_m$. If the next edge on the shortest path exceeds the remaining budget, the robot may hold even though partial progress along that physical edge would be possible. The resulting prefix is admissible on the graph and has metric length no larger than $s_i\Delta t$.

\begin{figure}[!t]
\centering
\figbox{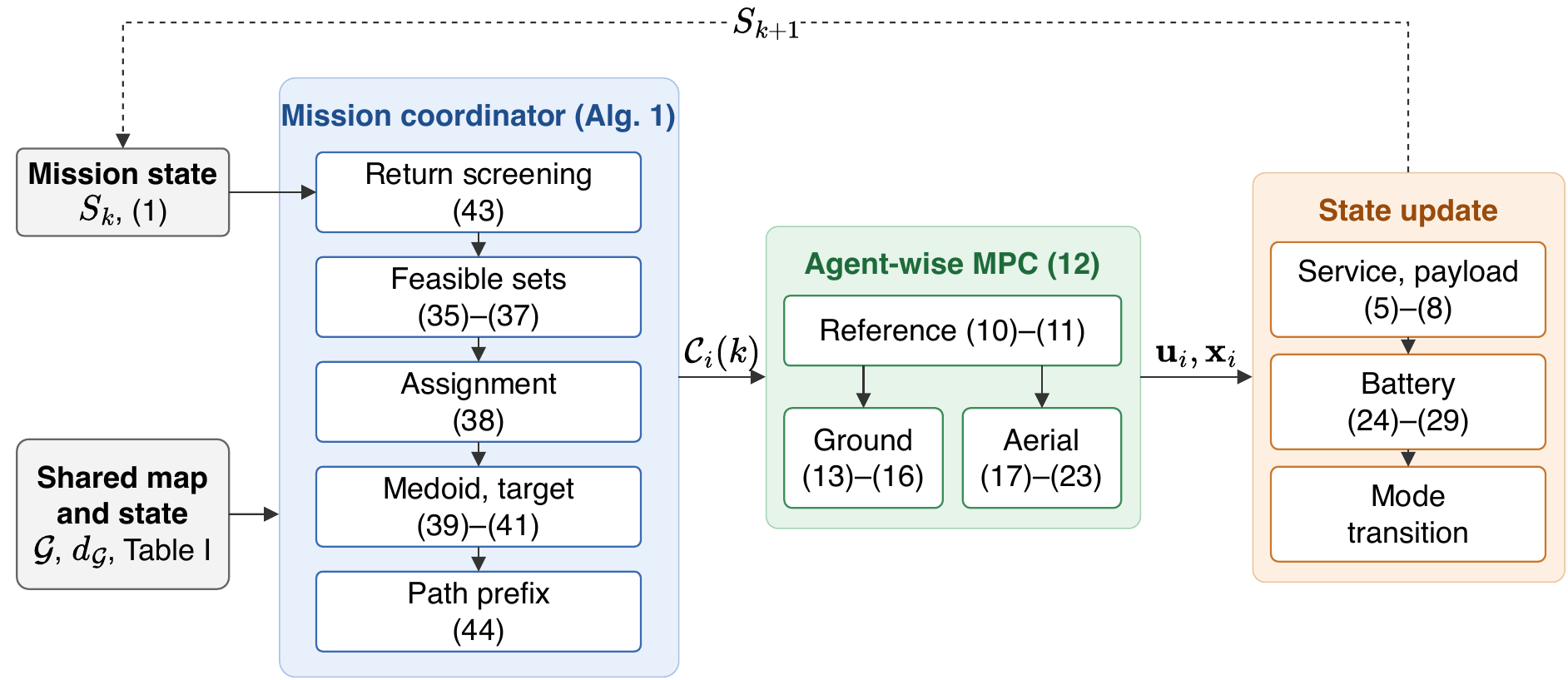}{\columnwidth}
\caption{Centralized mixed-dimensional mission coordination stack. The schematic abbreviates the service and assignment equations.}
\label{fig:architecture}
\end{figure}

Fig.~\ref{fig:architecture} summarizes the centralized stack. The shared mission state contains the mixed-dimensional graph, graph distances, robot nodes, world poses, battery states, payload states, service progress, active targets, and status labels.

\section{Analysis}
\label{sec:theory}

Let $G_i^{\rm svc}(q,u)$ and $G_i^{\rm ret}(q,u)$ denote the exact watt hours removed by the simulator when robot $i$ execute a service or return prefix over one sample from graph node $q$ to graph node $u$.

\begin{assumption}
[Sampled return reserve condition at each step]
\label{ass:return}
For every sample in which the robot returns to its charger, the coordinator selects a prefix ending at the node $u=q_i(k+1)$ that satisfies
\begin{equation}
R_i(q_i(k))\ge G_i^{\rm ret}(q_i(k),u)+R_i(u).
\label{eq:return_one_step_assumption}
\end{equation}
For every accepted service prefix ending at node $u$, the feasibility test implies
\begin{equation}
b_i(k)\ge G_i^{\rm svc}(q_i(k),u)+R_i(u)+\rho_iB_i.
\label{eq:service_one_step_assumption}
\end{equation}
The battery update removes the same cost $G_i^{\rm svc}$ or $G_i^{\rm ret}$ used in these inequalities, and charging never decreases $b_i$. If a prefix of whole edges would produce no progress away from the charger, the command is either rejected for certified operation or $R_i$ includes enough hold slack for \eqref{eq:return_one_step_assumption} to remain true.
\end{assumption}

\begin{theorem}[Positive invariance of modeled return reserve safety]
\label{thm:return}
Define the reserve safe set for returning to the charger as
\begin{equation}
\safe_i=\{(q,b):q=c_i\}\cup\{(q,b):b\ge R_i(q)+\rho_iB_i\},
\label{eq:safe_set}
\end{equation}
where $R_i(q)$ is the conservative sampled return energy from node $q$ to charger $c_i$. Also, if Assumption~\ref{ass:return} holds and $(q_i(0),b_i(0))\in\safe_i$, then $(q_i(k),b_i(k))\in\safe_i$ for all $k$.
\end{theorem}

\begin{IEEEproof}
If $q_i(k)=c_i$ and the robot is stopped or charged, the next state remains in $\safe_i$ by definition and because charging does not decrease $b_i$. If the robot executes an accepted service prefix to $u=q_i(k+1)$, Assumption~\ref{ass:return} gives \eqref{eq:service_one_step_assumption}.

After the battery update removes $G_i^{\rm svc}(q_i(k),u)$, the remaining battery satisfies $b_i(k+1)\ge R_i(q_i(k+1))+\rho_iB_i$. If the robot executes a return prefix to $u=q_i(k+1)$, \eqref{eq:return_one_step_assumption} and the battery update give
\begin{equation*}
\begin{aligned}
  b_i(k+1)&-R_i(q_i(k+1))-\rho_iB_i\\
  &\ge b_i(k)-R_i(q_i(k))-\rho_iB_i\ge0.
\end{aligned}
\label{eq:return_margin}
\end{equation*}
Therefore, every admissible service and return step preserves membership in $\safe_i$. Finally, induction over $k$ proves positive invariance.
\end{IEEEproof}

The union with $\{q=c_i\}$ in \eqref{eq:safe_set} is intentional. A robot can be safe while charging even if its raw battery fraction is below the reserve threshold for beginning a new sortie. Thus reserve safety away from the charger is a return energy certificate rather than a threshold on the raw state of charge. The margin for the empirical validation is
\begin{iequation}
\sigma_i(k)=b_i(k)-R_i(q_i(k))-\rho_iB_i,
\label{eq:reserve_margin_metric}
\end{iequation}
for all of samples with $q_i(k)\ne c_i$.

\begin{assumption}
\label{ass:prefix}
All graph edges have positive local length, and the stored distance table equals the graph distance in local graph units. The path prefix function is called with finite start and target nodes and a nonnegative local distance budget. When a numerical tolerance $\varepsilon_{\rm sp}$ is used in \eqref{eq:shortest_neighbor}, an accepted neighbor must also pass a strict descent test
\begin{equation}
d_{\G}^L(u,g)\le d_{\G}^L(q,g)-\varepsilon_{\rm dec}
\label{eq:strict_numeric_descent}
\end{equation}
for some $\varepsilon_{\rm dec}>0$, or the prefix routine must reject revisits with an explicit visited set.
\end{assumption}

\begin{theorem}[Termination and graph admissibility of prefix extraction]
\label{thm:prefix}
Under Assumption~\ref{ass:prefix}, the prefix extraction routine terminates after finitely many neighbor expansions. If it returns a nontrivial path
\begin{iequation}
\Gamma=(v_0,v_1,\ldots,v_m),
\label{eq:prefix_path}
\end{iequation}
then every consecutive pair $(v_j,v_{j+1})$ is an edge of $\G$, the local length satisfies
\begin{equation}
\sum_{j=0}^{m-1}\ell^L(v_j,v_{j+1})\le L^L,
\label{eq:prefix_budget}
\end{equation}
and each accepted edge lies on a stored shortest path to the target whenever the target is reachable. Consequently, the low-level execution layer get a prefix that is admissible on the graph whose metric length is no larger than $s_mL^L=s_i\Delta t$.
If no neighbor on a shortest path satisfies the tolerance test and fits within the remaining budget, the routine returns the current prefix, and the robot may not advance during that high-level sample.
\end{theorem}

\begin{IEEEproof}
The routine returns the current prefix immediately if the robot has reached the target, if no movement budget remain, or if the target cannot be reached from the current node. Otherwise, the finite neighbor set is enumerated. For any accepted neighbor on a shortest path, the exact equality case gives
\begin{equation*}
d_{\G}^L(v_{j+1},g)=d_{\G}^L(v_j,g)-\ell^L(v_j,v_{j+1})<d_{\G}^L(v_j,g).
\label{eq:strict_decrease}
\end{equation*}
With a numerical tolerance, Assumption~\ref{ass:prefix} enforces the same conclusion through \eqref{eq:strict_numeric_descent} or prevents cycles through a visited set. Therefore, the stored distance to the target strictly decreases after each accepted expansion, or no node can be revisited. Since the prefix routine checks whether each edge fit within the remaining budget before accepting it, all accepted edges satisfy \eqref{eq:prefix_budget}. A finite graph cannot contain infinitely many accepted expansions that strictly decrease the distance, and each appended node is selected from the current node's neighbor list. Multiplication of \eqref{eq:prefix_budget} by $s_m$ gives the metric prefix bound used by the graph corridor command.
\end{IEEEproof}

\begin{proposition}[Monotone service progress]
\label{prop:service_monotone}
For every demand node $v$ and every $k$, $x_v(k+1)\ge x_v(k)$. Therefore, $\chi(k)$ is nondecreasing and $\D_p(k+1)\subseteq\D_p(k)$.
\end{proposition}

\begin{IEEEproof}
Since $x_v(k)\le1$ and $\tau_i^{\rm svc}(k)\ge0$, the planned increment \eqref{eq:planned_service_update} is nonnegative. Because \eqref{eq:service_update} and the refill keep the payload nonnegative, the increment \eqref{eq:payload_limited_service_update} limited by the payload is also nonnegative. Consequently, \eqref{eq:service_update} gives $x_v(k+1)=\min\{1,x_v(k)+\Delta x_{i_v^\star}(k)\}\ge x_v(k)$ for a credited node, and a node that is not credited keeps its progress. No other update changes $x_v$. Each indicator in \eqref{eq:completion_fraction} is therefore nondecreasing, which gives both claims.
\end{IEEEproof}

This property does not imply finite completion, which still requires repeated feasible visitation of the pending demand nodes.

\section{Simulation Results and Scalability Analysis} \label{sec:sim}

\subsection{Environment, Team, and Parameters}
The detailed case uses four Husky-style ground robots and two DJI T50-style aerial robots on a graph with 1,394 nodes and 360 demand nodes. The simulation stores 301 high-levelsnapshots from 0 to 300 min. The mission coordinator is updated every 60~s, and the MPC of each agent uses a 5~s sampling time with a maximum horizon of 12 steps.

The charger coordinates, which are also the initial and final stored positions, are
\begin{equation*}
\begin{aligned}
  p_{c_1}^W&=(-87.5,-72.5), & p_{c_2}^W&=(-37.5,-72.5),\\
  p_{c_3}^W&=(37.5,-72.5), & p_{c_4}^W&=(87.5,-72.5),\\
  p_{c_5}^W&=(-50.0,52.5), & p_{c_6}^W&=(50.0,52.5),
\end{aligned}
\label{eq:chargers}
\end{equation*}
in meters. Table~\ref{tab:parameters} lists the graph, mission, vehicle, and MPC parameters; a value centered across the ground and aerial columns applies to both vehicle types. The ground values are at the scale of a Husky-class outdoor UGV \cite{clearpath_husky}; the aerial battery's capacity follows the DJI Agras T50 intelligent flight battery scale \cite{dji_agras_t50_specs}. The spray application rate is representative of UAV herbicide application studies \cite{paul2024spray}. The simulations were conducted in MATLAB R2026a on a MacBook Pro with an Apple M4 Pro processor. The code that reproduces every table and figure is available from the authors upon request.

\begin{table}
\caption{Simulation Parameters in the Detailed Run}
\label{tab:parameters}
\centering
\scriptsize
\setlength{\tabcolsep}{3pt}
\newcommand{\both}[1]{\multicolumn{2}{c}{#1}}
\begin{tabular}{@{}>{\raggedright\arraybackslash}p{0.37\columnwidth}>{\raggedright\arraybackslash}p{0.26\columnwidth}>{\centering\arraybackslash}p{0.14\columnwidth}>{\centering\arraybackslash}p{0.14\columnwidth}@{}}
\toprule
Quantity & Symbol & Ground & Aerial \\
\midrule
\multicolumn{4}{@{}l}{\textit{Graph, service, and mission}} \\
Graph nodes / edges & $|\V|,|\E|$ & \both{1394 / 4376} \\
Area / connector nodes & $\nu_v=1,2$ & \both{1198 / 196} \\
Regions / connector routes & $n_2,n_1$ & \both{9 / 16} \\
World field extent & -- & \both{approx. $800\times750$ m} \\
Local-to-world scale & $s_m$ & \both{50 m/unit} \\
Demand nodes & $|\D|$ & \both{360} \\
High-level samples; period & $K$, $\Delta t$ & \both{300; 60 s} \\
Graph weights & $w_{\rm area}$, $w_{\rm conn}$, $w_{\rm dem}$ & \both{1, 0.75, 7} \\
Liquid density; application rate & $\rho_\ell$, $a_{\rm app}$ & \both{1.0 kg/L; 100 L/ha} \\
Patch area; spray mass & $A_v$, $m_v^{\rm spray}$ & \both{156.25 m$^2$; 1.5625 kg} \\
\midrule
\multicolumn{4}{@{}l}{\textit{Vehicle, energy, payload, and assignment}} \\
Nominal graph speed & $s_i$ & 1.0 m/s & 6.0 m/s \\
Battery capacity & $B_i$ & 1024 Wh & 1567 Wh \\
Reserve fraction & $\rho_i$ & 0.15 & 0.25 \\
Motion energy coeff. & $\mu_i$ & 0.08 Wh/m & -- \\
Idle / return power & $P_i^{\rm idle}$ & 60 W & -- \\
Service power & $P_i^{\rm svc}$ & 80 W & 2500 W \\
Service dwell time & $\delta_i$ & 90 s & 60 s \\
Service radius & $r_i^{\rm svc}$ & 20 m & 35 m \\
Initial/refill payload & $\bar\ell_i$ & 40 kg & 10 kg \\
Full charge time & $T_i^{\rm ch}$ & 10800 s & 720 s \\
Charge efficiency & $\eta_i^{\rm ch}$ & 0.92 & 0.88 \\
Charge taper coefficient & $\gamma_i$ & 0.25 & 0.55 \\
Minimum charge taper factor & $\eta_i^{\rm min}$ & \both{0.1} \\
Maximum sortie time & $T_i^{\rm sortie}$ & 240 min & 20 min \\
Area efficiency factor & $\eta_{\tau_i}^{\rm area}$ & 0.9 & 1.25 \\
Connector efficiency factor & $\eta_{\tau_i}^{\rm conn}$ & 1.1 & 0.85 \\
Cruise altitude & $z_{\rm cr}$ & -- & 4 m \\
Takeoff/landing transition time & $T_{\rm tr}$ & -- & 20 s \\
Body / reference mass & $m_i^{\rm body}$, $m_i^{\rm ref}$ & -- & 52 / 92 kg \\
Reference hover power & $P_i^{\rm hover,ref}$ & -- & 5200 W \\
Flight drag / climb power coeff. & $\kappa_{d,i}$, $\kappa_{c,i}$ & -- & 18 / 320 \\
\midrule
\multicolumn{4}{@{}l}{\textit{MPC bounds and weights}} \\
Sample time; horizon & $T_s$, $N_p$ & \both{5 s; 12} \\
Horizontal speed bound & $v_g^{\max}$, $v_{xy,a}^{\max}$ & 1.0 m/s & 6.0 m/s \\
Vertical speed bound & $v_{z,a}^{\max}$ & -- & 3.0 m/s \\
Horizontal accel. bound & $a_g^{\max}$, $a_{xy,a}^{\max}$ & 0.45 m/s$^2$ & 2.50 m/s$^2$ \\
Vertical accel. bound & $a_{z,a}^{\max}$ & -- & 1.80 m/s$^2$ \\
Yaw-rate bound & $\omega_g^{\max}$ & 0.60 rad/s & -- \\
Yaw-accel. bound & $\alpha_g^{\max}$ & 1.60 rad/s$^2$ & -- \\
Wheel track scaling & $L_i$ & 0.555 m & -- \\
Position / terminal weight & $q_p$, $q_f$ & \both{1 / 8} \\
Control effort / rate weight & $r_u$, $r_{\Delta u}$ & \both{0.08 / 0.75} \\
Horizontal speed penalty & $q_{v,a}$ & -- & 0.05 \\
\bottomrule
\end{tabular}
\end{table}

\subsection{Deployment, Completion, and Energy Results}
\begin{figure*}[!t]
\centering
\figbox{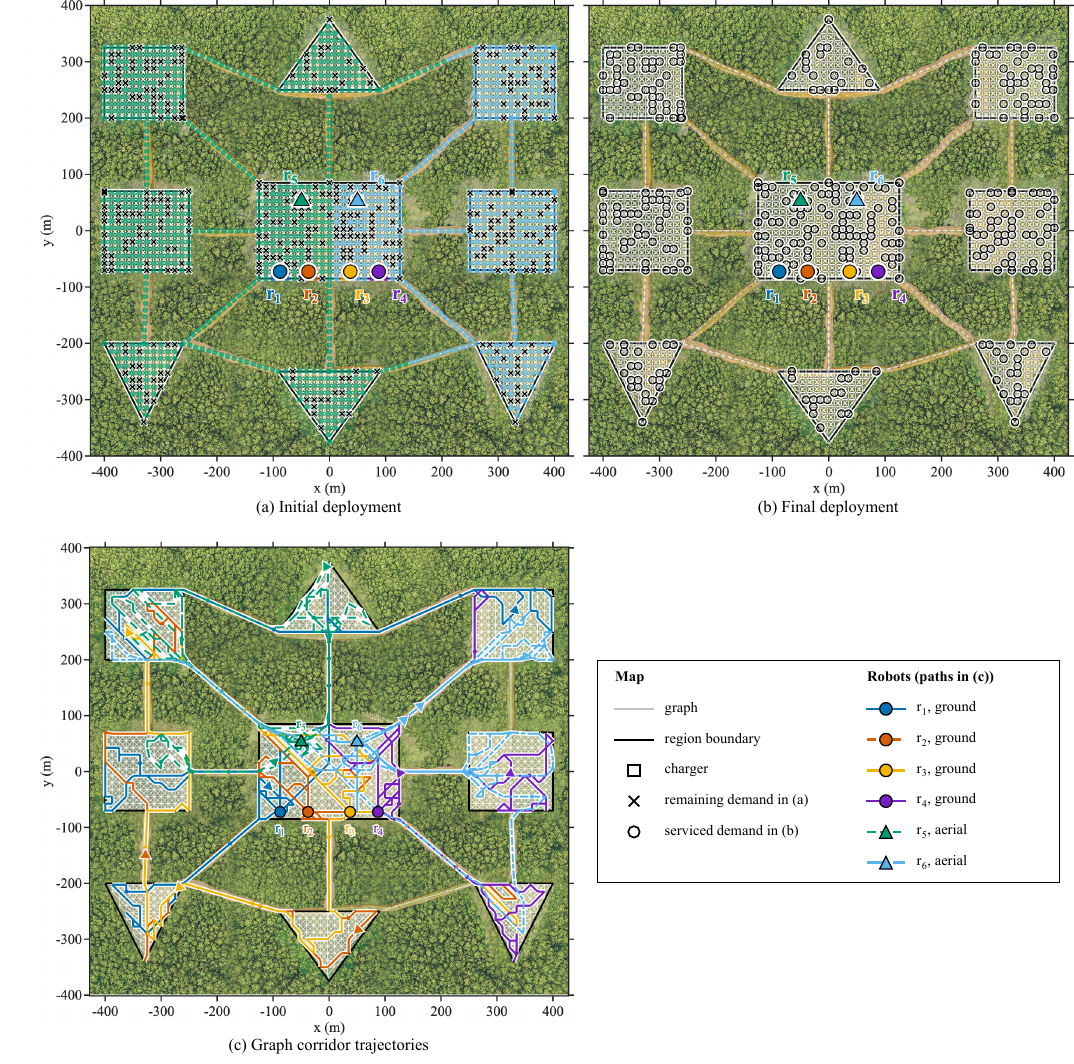}{\textwidth}
\caption{Deployment and graph corridor trajectories in the detailed run; one legend serves all three panels. (a) Initial graph, pending demand, chargers, robot locations, and active partitions. (b) Terminal snapshot at 300 min with all demand serviced and all robots at chargers. (c) Executed graph corridor paths.}
\label{fig:deployment_trajectory}
\end{figure*}

Fig.~\ref{fig:deployment_trajectory} combines the initial deployment, final deployment, and graph corridor trajectories. The initial display shows the 800 m by 750 m graph, remaining demand, chargers, and initial active partitions. At 300 minute, all 360 demand nodes are serviced and all robots are at their charger.

Service completion reached 25\%, 50\%, 75\%, 90\%, and 99\% at 37, 128, 180, 246, and 277 min, respectively, and first reached 100\% at 284 min. The largest number of partially serviced but unfinished demand nodes was 10 at 127 min.

 Ground robot travel ranged from 3.941 to 4.641 km, cumulative energy use from 513.5 to 631.3 Wh, spray use from 78.02 to 109.41 kg, minimum payload from 0.73 to 1.28 kg, and minimum battery fraction from 0.693 to 0.805. Each aerial robot completed 10 return and 10 charge events. Aerial travel ranged from 6.872 to 8.081 km, cumulative energy use from 10.561 to 10.873 kWh, spray use from 97.12 to 100.0 kg, and minimum battery fraction from 0.194 to 0.252; both aerial robot payloads reached zero. Only $r_6$ fell below the nominal 0.25 reserve, and only when it was returning to, or was at, its charger.

\subsection{Low-Level Execution Diagnostics}
\begin{figure}
\centering
\begin{minipage}[t]{0.42\textwidth}\centering
\figbox{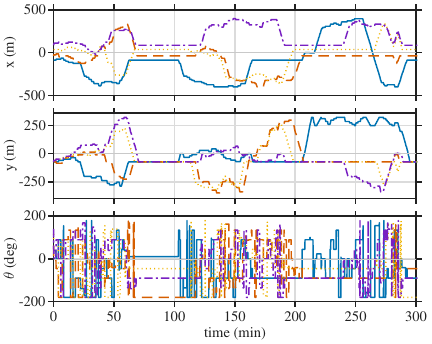}{\linewidth}\\[-0.5ex]
(a) States
\end{minipage}\hfill
\begin{minipage}[t]{0.42\textwidth}\centering
\figbox{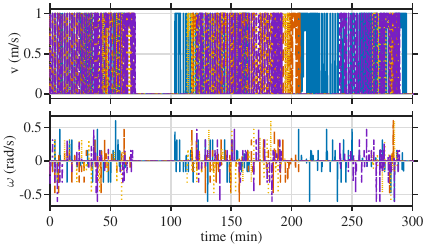}{\linewidth}\\[-0.5ex]
(b) Control inputs
\end{minipage}\hfill
\begin{minipage}[t]{0.42\textwidth}\centering
\figbox{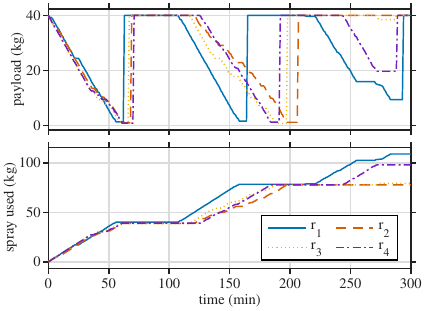}{\linewidth}\\[-0.5ex]
(c) Payload and spray use
\end{minipage}
\caption{Ground robot execution diagnostics for $r_1$-$r_4$. (a) Reconstructed planar positions and wrapped heading. (b) Forward speed and yaw-rate commands reconstructed from the enforced graph corridor. (c) Payload and cumulative spray use. }
\label{fig:ground_execution}
\end{figure}

\begin{figure}[!t]
\centering
\begin{minipage}[t]{0.42\textwidth}\centering
\figbox{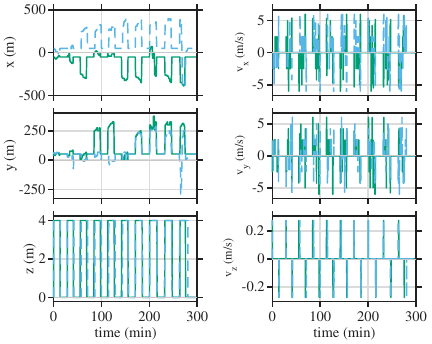}{\linewidth}\\[-0.5ex]
(a) States
\end{minipage}\hfill
\begin{minipage}[t]{0.42\textwidth}\centering
\figbox{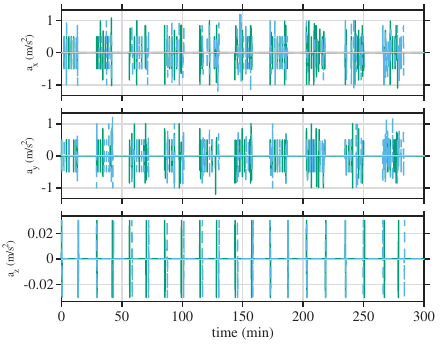}{\linewidth}\\[-0.5ex]
(b) Reconstructed accelerations
\end{minipage}\hfill
\begin{minipage}[t]{0.42\textwidth}\centering
\figbox{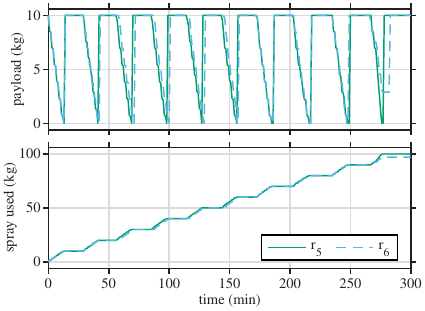}{\linewidth}\\[-0.5ex]
(c) Payload and spray use
\end{minipage}
\caption{Aerial robot execution diagnostics for $r_5$ and $r_6$. (a) Position and velocity histories. (b) Reconstructed acceleration commands. (c) Payload and cumulative spray use. The payload sawtooth pattern corresponds to service, return, charge, and refill cycles.}
\label{fig:aerial_execution}
\end{figure}

Figs.~\ref{fig:ground_execution} and \ref{fig:aerial_execution} combine the low-level state, command, and payload histories. These plots are reconstructed graph corridor execution histories. Ground forward speed is nonnegative and bounded by 1 m/s, yaw-rate commands are bounded by approximately $\pm0.6$ rad/s, and heading jumps at $\pm180^\circ$ are wrapping artifacts. Aerial altitude switches between ground and the 4 m cruise reference; horizontal velocities remain within the configured 6 m/s limit. The mean and maximum solver times were 12.5 ms and 39.8 ms, respectively.

\subsection{Scalability Study}
\label{sec:scalability}
\subsubsection{Sweep Design}The scalability sweep evaluates the high-level mission coordination layer on the same mixed-dimensional environment class. In all cases the low-level MPC execution layer is disabled, so runtime includes assignment, medoid computation, return/charge logic, service and payload updates, and graph prefix extraction, but not SQP solves or graph corridor postprocessing.

The 132 deterministic cases combine fleet sizes
\begin{iequation}
N\in\{3,6,9,11,14,16,24,32,40,45,50\},
\label{eq:scalability_fleet_sizes}
\end{iequation}
demand counts
\begin{iequation}
|\D|\in\{80,160,240,320,400,520\},
\label{eq:scalability_demand_counts}
\end{iequation}
and two graph resolutions: 1040 nodes/3055 edges at 15 m spacing and 1394 nodes/4376 edges at 12.5 m spacing. The graph with 1394 nodes matches the size used in the detailed run, but the sweep covers only the high-level layer and is therefore not directly comparable to the detailed execution audit over 300 min.
The compact workload metrics are
\begin{equation*}
\lambda_{\rm dem}=\frac{|\D|}{N}, \qquad S_{\rm prob}=\frac{N(|\V|+|\E|)}{10^3}.
\label{eq:scalability_metrics}
\end{equation*}
Across the sweep, $\lambda_{\rm dem}=1.60$ -- 173.33 nodes/vehicle, with median 13.33, and $S_{\rm prob}=12.3$ -- 288.5. Each case uses the payload and service settings of the detailed run and $\Delta t=60$ s. All 132 case reached complete service, in 13--803 min with a median of 65.5 min. Each case had 5--95 payload refill and 0--58 return with an empty payload.

\subsubsection{Observed Scaling Trends} 
\begin{figure}
\centering
\figbox{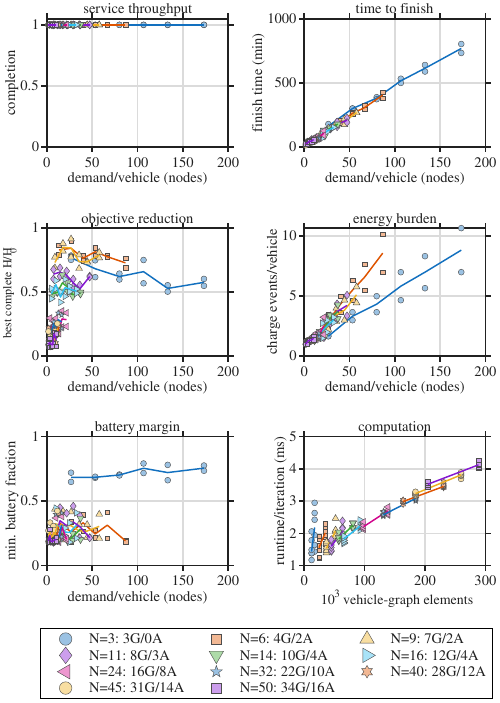}{\linewidth}
\caption{Scalability summary for 132 high-level cases with the low-level MPC layer disabled. All cases reach complete service; finish time and charge events grow mainly with demand per vehicle. Markers denote deterministic cases, and connecting lines showing the trend.}
\label{fig:scalability_mixed}
\end{figure}

Fig.~\ref{fig:scalability_mixed} summarizes the sweep. All plotted cases reach completion, so the main workload trend is finish time. Completion time grows strongly with demand per vehicle because additional demand increases dwell, travel, spray use, return, refill, and charging.

The objective reduction panel uses the same diagnostic cost convention as the detailed run. Its ratio is not an optimality gap because $H(k)$ excludes backlog, is not accumulated, and can drop when active feasible partitions become empty. Likewise, the battery panel is a diagnostic of the raw state of charge and does not replace the reserve margin $\sigma_i(k)$.

High-level runtime increases approximately with $S_{\rm prob}$ and remains between 1.173 and 4.268 ms per 60 s planning sample over the tested graphs, with a median of 2.280 ms. Over this range, the high-level layer was not the computational bottleneck, although these timings exclude low-level execution.

\subsection{Comparison With Existing Methods}
\label{sec:comparison}
\subsubsection{Baselines}

The proposed graph-based mission coordinator is compared with two
coverage strategies adapted from the literature. To isolate the effect of node assignment and target selection, only Lines~\ref{alg:line_assign}-\ref{alg:line_unassigned} of Algorithm~\ref{alg:high-level-supervisor} are replaced. All methods share the graph, vehicle parameters, path-prefix extraction, MPC layer, service crediting, and energy, payload, and charging updates. The first baseline, termed energy-blind Voronoi, follows distance-based Voronoi coverage strategies \cite{liu2021mixed,nair2024robust} and assigns each node to the robot at the shortest graph distance. It omits the speed, efficiency, energy, and payload terms of \eqref{eq:screened_score} and does not use the candidate set \eqref{eq:fallback_candidates}. The second baseline, termed block sweep, serves the demand in each crop block along boustrophedon rows, following coverage strategies used in \cite{mier2023fields2cover,gong2024resilient}. A robot without a block is sent to the nearest block that has pending demand and no assigned robot. Once every such block is occupied, an additional robot joins the block with the most pending nodes per assigned robot and sweeps it from the opposite end. In addition, three ablations remove the energy screen \eqref{eq:feasible_set}, the payload screen \eqref{eq:payload_feasible_set}, and the efficiency factors \eqref{eq:efficiency} from the proposed coordinator.

\subsubsection{Evaluation Protocol}Each method is evaluated on the same 30 demand layouts, so that the results are paired by layout. The first layout is that of the detailed run, on which the proposed coordinator again completes the mission in 284 min. The nominal mission is simulated with the MPC layer in the loop, whereas the remaining missions in Table~\ref{tab:comparison} use the high-level execution of the scalability study. Differences between methods are assessed with the Wilcoxon signed-rank test over the 30 pairs, with the Holm correction applied within each mission.

\begin{table}
\caption{Median Completion Time (min) Over 30 Paired Layouts}
\label{tab:comparison}
\centering
\scriptsize
\setlength{\tabcolsep}{2pt}
\begin{tabular}{@{}lcccccccc@{}}
\toprule
& MPC & \multicolumn{7}{c}{High-level execution} \\
\cmidrule(lr){2-2}\cmidrule(l){3-9}
Method & Nominal & 160 & 520 & 3G/3A & 40 kg & Loss & Late & +20\% \\
\midrule
Proposed & \textbf{278.5} & \textbf{136.0} & \textbf{383.0} & \textbf{287.0} & \textbf{295.5} & \textbf{311.0} & \textbf{291.0} & \textbf{306.5} \\
Energy-blind Voronoi & 311.0 & 154.5 & 435.5 & 318.0 & 332.0 & 350.0 & 319.0 & 334.5 \\
Block sweep & 294.5 & 137.0 & 410.5 & 291.5 & 323.0 & 340.0 & 310.0 & 330.0 \\
\bottomrule
\end{tabular}\\[2pt]
\begin{minipage}{\columnwidth}\scriptsize
Nominal: the detailed-run mission. 160, 520: demand nodes. 3G/3A: three ground and three aerial robots. 40 kg: aerial refill payload at rated capacity. Loss: $r_5$ lost at 60 min. Late: 25\% of demand revealed at 60 min. +20\%: realized energy 20\% above the planning model. Bold: shortest in the column.
\end{minipage}
\end{table}

\begin{figure}
\centering
\figbox{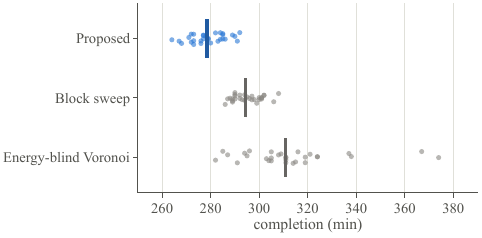}{\columnwidth}
\caption{Completion time on the nominal mission with MPC in the loop. Dots are the 30 layouts and bars are medians.}
\label{fig:comparison}
\end{figure}

\subsubsection{Nominal Mission}The first column of Table~\ref{tab:comparison} and Fig.~\ref{fig:comparison} report the results for the nominal mission. All 1080 runs of the study completed their missions, and in no run did a robot serve below its reserve $\rho_iB_i$ or deplete its battery away from its charger.

The proposed coordinator achieved a median completion time of 278.5 min, whereas the block-sweep and energy-blind Voronoi baselines were slower by a median of 5.5\% and 11.3\%, respectively, over the paired layouts (Holm-corrected $p<0.001$). It also consumed the least energy, with a median of 23.5 kWh, compared with 24.8 kWh for block sweep and 26.0 kWh for energy-blind Voronoi. A ground robot is considered parked when it is in service mode before mission completion but neither moves nor sprays. Under energy-blind Voronoi, ground robots were parked for a median of 64 robot-min, compared with 11 robot-min under the proposed coordinator and 10 robot-min under block sweep.

The median lower bound for the nominal mission is 138.6 min; thus, the completion time of the proposed coordinator is within a factor of 2.01 of the bound. For the 160-node, 520-node, 3G/3A, and 40 kg missions, the median bounds are 43.4, 215.3, 137.1, and 117.5 min, corresponding to factors of 3.13, 1.78, 2.09, and 2.51, respectively.

\subsubsection{Ablations}The three ablations were evaluated on the nominal and 40 kg missions, and none of them changed the completion time significantly on either mission (Holm-corrected $p>0.05$). Removing the payload screen left every run unchanged, because a robot that fails \eqref{eq:payload_feasible_set} has already been directed to return by the payload-empty rule. Without the energy screen or the efficiency factors, the median completion time on the nominal mission was 279.0 or 276.5 min, respectively, compared with 278.5 min for the proposed coordinator; on the 40 kg mission, it was 294.5 or 292.5 min, compared with 295.5 min.

\subsubsection{Workload and Disturbances}The remaining columns of Table~\ref{tab:comparison} vary the demand, fleet composition, and aerial payload, and introduce three disturbances. The proposed coordinator was faster than energy-blind Voronoi on every mission, by a median of 9.8\%-12.5\% (Holm-corrected $p<0.001$). It was also faster than block sweep on every mission except the 160-node mission, by 2.1\%-9.6\%. On the 160-node mission, the two methods differed by 0.4\%, which was not statistically significant.

\subsubsection{Computational Cost}In a serial run on the layout of the detailed run, the mean decision time per 60 s sample was 1.40 ms for the proposed coordinator and 0.38--1.05 ms for the baselines.

\section{Conclusion}
\label{sec:conclusion}

This paper developed an energy- and payload-aware graph-based mission coordinator for heterogeneous agricultural field service missions in farms that crop blocks are connected through narrow lanes and headland paths. The proposed labeled metric graph representation unifies mixed-dimensional routing while retaining the information required for treatment progress monitoring. The detailed simulation demonstrated the intended interaction among these components, with all 360 demand nodes serviced by 284 min on a graph with 1394 nodes. The vehicle histories also showed how the two platforms differ. Aerial vehicles required frequent returns and charging due to their smaller tank and battery, whereas ground vehicles provided slower service with longer endurance.

The scalability study further showed that all 132 tested cases completed their missions. The computation time of the coordinator remained below 5 ms per iteration for configurations containing up to 50 robots and 5770 graph elements. In the comparison with block-sweep and Voronoi coverage baselines over 30 paired layouts, the coordinator was faster on every tested mission except one tie with block sweep. Future work will integrate the obstacle- and terrain-aware adaptive graph weighting, together with online edge updates, local replanning, connector reservations, collision avoidance, and return cost margins accounting for wind, terrain slip, aerodynamic effects of payload, actuator delays, and traffic interactions. Validation on physical ground-aerial fleets in representative crop field environments will provide the final assessment of the framework under realistic operational conditions.

\bibliographystyle{IEEEtran}
\bibliography{references}

\end{document}